\documentclass[sigconf]{acmart}

\usepackage{graphicx,subcaption}
\usepackage{amsmath}
\usepackage{enumitem}

\usepackage[svgnames]{xcolor} 

\usepackage{wrapfig}

\usepackage{multirow}
\usepackage{colortbl}
\usepackage{pifont}
\usepackage{makecell}

\usepackage{bm}

\usepackage[most]{tcolorbox}
\usepackage{xcolor}
\usepackage{fontawesome5} 

\newcommand{\webpage}{\href{https://prabinrath.github.io/vla-user-study-webpage/}{webpage}}
\AtBeginDocument{%
  }

\setcopyright{acmlicensed}
\copyrightyear{2027}
\acmYear{2027}
\setcopyright{cc}
\setcctype{by}
\acmConference[HRI '27]{Proceedings of the 2027 ACM/IEEE International Conference on Human-Robot Interaction}{March 08--12, 2027}{Santa Clara, CA, USA}
\acmBooktitle{Proceedings of the 2027 ACM/IEEE International Conference on Human-Robot Interaction (HRI '27), March 08--12, 2027, Santa Clara, CA, USA}
\acmDOI{10.1145/3833868.3874472}
\acmISBN{979-8-4007-2893-8/2027/03}

\begin{document}

\title[Can the General Public Teach Robots Using VLAs?]{Can the General Public Teach Robots Using Vision-Language-Action Models? A Study on the Utility of VLAs and Data Collection Interfaces for Diverse User Populations}



\author{Weiwei Gu}
\authornote{Equal contribution.}
\email{weiweigu@asu.edu}
\affiliation{
    \institution{Arizona State University}
    \city{Tempe}
    \state{Arizona}
    \country{USA}
}

\author{Prabin Kumar Rath}
\authornotemark[2]
\email{prath4@asu.edu}
\affiliation{
    \institution{Arizona State University}
    \city{Tempe}
    \state{Arizona}
    \country{USA}
}

\author{Prabhath Adireddi}
\email{padiredd@asu.edu}
\affiliation{
    \institution{Arizona State University}
    \city{Tempe}
    \state{Arizona}
    \country{USA}
}

\author{Kartikay Milind Pangaonkar}
\email{kpangaon@asu.edu}
\affiliation{
    \institution{Arizona State University}
    \city{Tempe}
    \state{Arizona}
    \country{USA}
}

\author{Anmol Gupta}
\email{agupt374@asu.edu}
\affiliation{
    \institution{Arizona State University}
    \city{Tempe}
    \state{Arizona}
    \country{USA}
}

\author{Anant Sah}
\email{asah4@asu.edu}
\affiliation{
    \institution{Arizona State University}
    \city{Tempe}
    \state{Arizona}
    \country{USA}
}

\author{Anudeep Sai Gottapu}
\email{agottap1@asu.edu}
\affiliation{
    \institution{Arizona State University}
    \city{Tempe}
    \state{Arizona}
    \country{USA}
}

\author{Nakul Gopalan}
\email{nakul.gopalan@asu.edu}
\affiliation{
    \institution{Arizona State University}
    \city{Tempe}
    \state{Arizona}
    \country{USA}
}
\renewcommand{\shortauthors}{Gu et al.}
\begin{abstract}
Recent vision-language-action (VLA) models have shown promising capabilities for learning general-purpose robotic behaviors from large-scale expert demonstrations and few-shot fine-tuning.
However, little is known about how effectively the general population can control and teach novel skills to robots using these general-purpose VLA models.
We investigate these questions with a state-of-the-art~(SoTA) VLA, and two widely used robot demonstration interfaces -- GELLO~\cite{gello} and a VR headset~\cite{quest}, through two separate within-subjects experiments targeting younger (YAs) ($N=24$) and older adults (OAs) ($N=12$).
We find that both YAs and OAs favor performing the tabletop manipulation tasks themselves over instructing the VLA-controlled robot. 
Both populations report significantly lower workload ($p<.05$ for both) and significantly higher trust ($p<.001$ for younger adults; $p<.05$ for older adults) for manually completing the tasks themselves compared with verbal instruction.
When YAs teach the robot, the task being taught significantly affects downstream VLA performance ($p<.005$). 
Although the estimated effect is large with high uncertainty, no significance was found for the teaching interface~($p=.051$).
Additionally, younger adults are willing to voluntarily invest time and effort in teaching the VLA through teleoperation, spending an average of \(7.44\) minutes (\(SD=6.47\)) and providing an average of $10.00$ demonstrations ($SD=10.04$) when given the opportunity to continue teaching.
Overall, our results reveal a gap between the promise of general-purpose robot learning and how well current VLA systems support general users in commanding and teaching robots.
Further details are on our project webpage.\footnote{\url{https://prabinrath.github.io/vla-user-study-webpage/}}
\end{abstract}


\begin{teaserfigure}
    \centering
    \includegraphics[width=\textwidth]{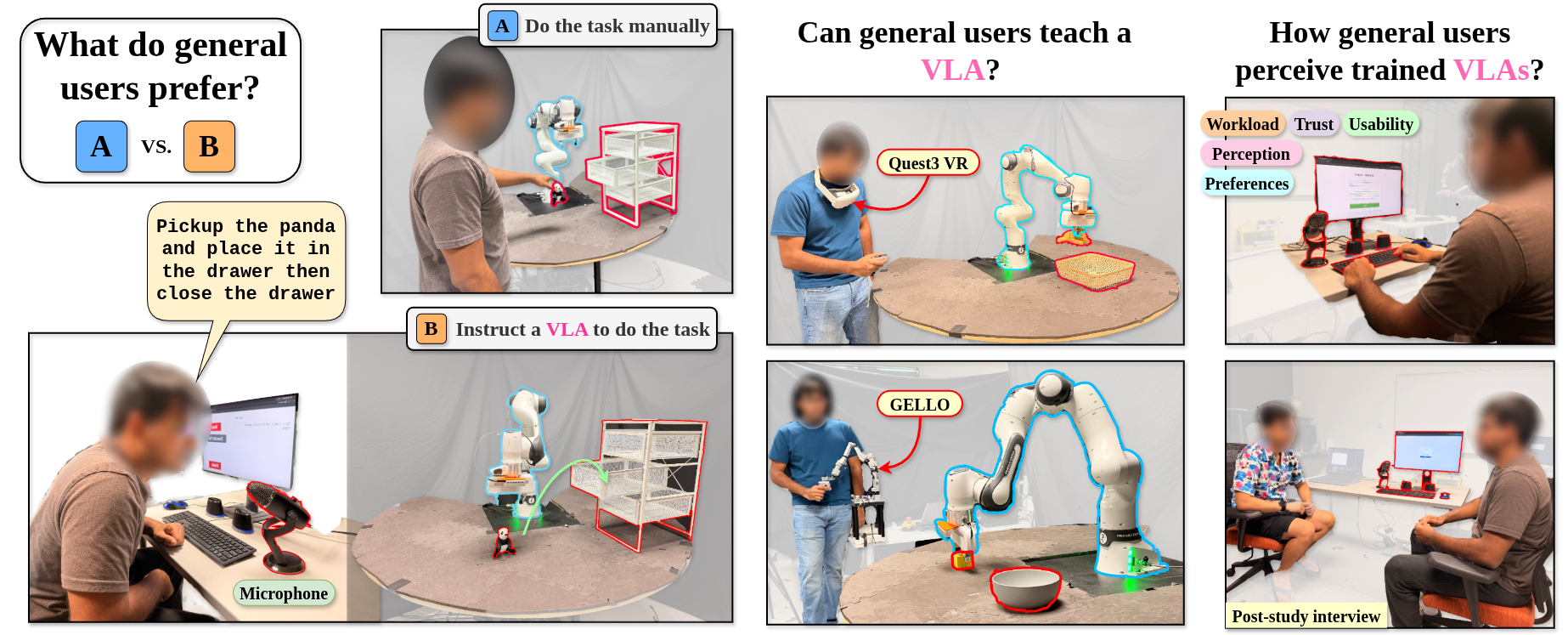}
    \caption{Our three-phase study design for evaluating the utility of VLAs for general users. In Phase 1, users compare performing a task themselves with commanding a VLA to perform the same task. In Phase 2, users collect demonstrations using modern teleoperation systems to teach the robot new tasks. Finally, users complete quantitative and qualitative surveys to provide feedback on their experience with the robot system after observing the robot's learned behavior.}
    \label{fig:banner}
\end{teaserfigure}

\received{2026-09-18}
\received[accepted]{2026-11-30}
\settopmatter{authorsperrow=4}
\maketitle

\section{Introduction}

In robot learning from demonstrations~(LfD), vision-language-action (VLA) models have shown significant progress towards general-purpose robot controllers operating in everyday environments such as households with vision and language inputs~\cite{pi07,pi05}.
Trained on large-scale vision and robot data, these models achieve SoTA instruction following, task generalization, and few-shot learning when used by experts~\cite{pi05, bjorck2025gr00t, zheng2026x, pi07, vlasurvey}, yet a truly generalist policy for arbitrary tasks in unseen environments remains beyond their reach~\cite{vlasurvey}.
To meet users' diverse and personalized needs, VLA-trained robots must therefore interact with users and learn novel tasks from them~\cite{interactive-learning}.
This raises two open questions: first, how well do VLAs perform when commanded by non-expert users, in terms of both objective task success and users' subjective perception; second, whether VLAs can learn from demonstrations provided by non-expert users using industry-standard interfaces~\cite{quest, gello}.

The effectiveness of general end users in interacting with and teaching robots has long been an important problem in human-robot interaction research~\cite{nakul-lfd-study, kinesthetic-robot-teaching, sakr2023everydayusersefficientlyteach, roboteach, demonstration-quality-study, hedlund2024developing}.
Prior studies have investigated the performance of the robot when taught using different methodologies and interfaces. 
Researchers have investigated whether non-experts can provide effective demonstrations, how the quality of user-provided demonstrations affects learning, and how feedback helps users teach robots~\cite{nakul-lfd-study, sakr2023everydayusersefficientlyteach, demonstration-quality-study, teaching-the-teacher}. 
Moreover, other works have examined how users perceive and respond to learning-enabled robots, including their trust, usability, workload, and teaching behavior as these systems improve~\cite{ user-attitude-paper, kinesthetic-robot-teaching, roboteach}.
Collectively, these studies provide important insights into both the factors that affect learning from non-expert demonstrations and the factors that shape users' attitudes toward teaching robots. 
Compared to prior LfD methods, VLAs show stronger language understanding, task generalization, and few-shot learning capabilities.
However, whether these abilities extend to general users, and how they shape users' perceptions of robots that learn, is largely unknown.
The role of the interfaces used to collect data for VLAs also remains underexplored, especially across demographic groups.

To address this gap, we study the interaction between novice users and SoTA robot learning systems by jointly investigating two core questions. 
First, we investigate the performance of a VLA-based robot commanded by general users through natural language, and the users' perception of this interaction.
Secondly, we examine how effectively a SoTA VLA can learn from demonstrations provided by novice users with two industry-standard data-collection interfaces -- a leader-follower arm and a VR Headset.
We compare the subjective preferences, workload, and the objective performance of the resulting data for downstream robot learning.
To investigate these questions, we conduct two IRB-approved human-subjects experiments with disparate age groups of younger and older adults. 
In summary, our contributions are as follows:
\begin{itemize}[leftmargin=0pt]
    \item Through two IRB-approved studies, we investigate how users in two age groups command and teach robots using a SoTA Vision-Language-Action (VLA) model, $\pi_{0.5}$, on tabletop manipulation tasks across two teleoperation interfaces.
        \item We identify a gap between the promise of VLAs and what they currently offer general users on tabletop tasks. On the task taught by users that requires higher precision, the VLA objectively achieves a significantly lower success rate~($p<.005$). Also, users subjectively report significantly lower workload~($p<.05$) and higher trust when performing tasks themselves than when commanding the VLA~($p<.001$).
    \item Across age groups, our findings with a VLA are largely consistent with prior LfD work~\cite{hedlund2024developing}: older adults can teach the robot, but at a higher cost in teaching effort. They experience significantly more demonstration failures than younger adults on the same task, while we do not find a significant difference in the success of policies trained from their successful demonstrations.
\end{itemize}

\section{Related Works}
\noindent\textbf{Vision-Language-Action Models}
Vision-Language-Action (VLA) \cite{vlasurvey} models are multimodal robot policies typically trained via supervised imitation learning on large-scale robot demonstration datasets~\cite{droid, embodimentcollaboration2025openxembodimentroboticlearning}. 
Pre-training VLAs on large corpora of multi-task robot datasets has shown promising generalization capabilities, including visual robustness to novel scenes~\cite{pi05}, adaptation to new embodiments~\cite{zheng2026x}, and sample efficiency for learning new tasks~\cite{kim2025fine}.
VLA training is typically initialized from a VLM pre-trained on internet-scale vision-language data~\cite{kim2024openvla, pi05, vlasurvey}. However, despite being pre-trained on large datasets, VLAs remain susceptible to failures in unseen task domains~\cite{pangaonkar2026stagecraft} and often require additional fine-tuning data to adapt to novel environments, tasks, and robot embodiments. This need for additional demonstrations motivates our user study, where we investigate how effectively the general public can teach robots new tasks by providing demonstrations through teleoperation devices.

\noindent\textbf{Robot Teaching Interfaces}
Teleoperation provides a direct way for humans to teach manipulation skills by controlling a robot and recording the resulting demonstrations. Traditional approaches commonly use kinesthetic teaching~\cite{akgun2012trajectories} and general-purpose controllers such as 3D SpaceMouse~\cite{3dconnecxion2023spacemouse} to command the robot's end-effector pose. While effective for robot teaching, these approaches can be inefficient for collecting data at the scale required by VLAs. More recent systems such as GELLO \cite{gello} and VR headsets~\cite{quest} have therefore been developed as teleoperation interfaces for efficiently collecting high-quality robot demonstrations.

Beyond teleoperation, recent work explores collecting demonstrations without directly controlling the robot using a portable handheld interface to collect in-the-wild human manipulation demonstrations for robot learning~\cite{umi}.
Other approaches learn directly from human demonstration videos, removing the need for dedicated robot teaching interfaces~\cite{okami,phantom}.
While these emerging approaches provide promising alternatives for scalable robot data collection, they require significantly more demonstrations than teleoperation to train competent policies due to the embodiment gap between data collection and deployment~\cite{surendran2026bridging}. In contrast, teleoperation remains a prevalent method for sample-efficient robot policy training by collecting demonstrations directly on the target robot, which we consider necessary for the purpose of our user study. We therefore focus on two representative modern teleoperation paradigms: VR-based control and the GELLO leader-follower system.

\noindent\textbf{Non-Expert Robot Teaching}
Prior work has extensively investigated how non-expert users interact with and teach robots.
User studies have examined whether non-experts can effectively teach robots long-horizon tasks through abstractions and demonstrations~\cite{nakul-lfd-study}, and 
how non-experts' teaching behaviors evolve with experience~\cite{kinesthetic-robot-teaching}.
Focusing on learning from demonstrations, the quality of demonstrations provided by non-experts has been investigated~\cite{demonstration-quality-study}, and further studies have shown that non-experts can become more effective robot teachers~\cite{sakr2023everydayusersefficientlyteach}.
A study closely related to our work investigated robot teaching across younger and older populations by soliciting demonstrations from both groups and learning the demonstrated tasks using ProMPs~\cite{hedlund2024developing}.
Together, these studies provide insights into both the effectiveness of non-expert robot teaching and the human experience around it.

Recent works have evaluated the effectiveness of modern teleoperation devices for imitation learning through user studies involving non-expert users~\cite{audonnet2024breaking, smith2024towards, aoki2026user, zhou2026static}. 
However, these studies have not examined how demonstrations collected with modern teaching devices such as GELLO~\cite{gello} and VR~\cite{quest} affect VLA learning performance.
Our user study addresses this gap by evaluating user-provided demonstrations through the downstream performance of VLAs trained on them, allowing us to assess how effectively general users can teach SoTA VLAs.

\section{Study Design}

Our study is designed to investigate how general users interact with and teach VLA-controlled robots.
As the state of the art in general-purpose robot learning, VLAs provide a representative platform for studying current robot learning systems.
For robot teaching, we select two industry-standard teleoperation interfaces: a leader-follower setup and a VR-based interface.
The study focuses on tabletop manipulation, a domain in which VLAs have demonstrated promising performance when trained with expert-provided demonstrations.
To capture experiences across different age groups, we conduct two separate studies with younger adults (YA) and older adults (OA).
With the OA population, we aimed to study how a population that stands to benefit from robotic assistance interacts with the robot, investigating the core variables of our study.
OAs therefore command the robot on one task and teach it one task.
With the YAs, we additionally examine the effect of task complexity given a fixed number of demonstrations, and their willingness to teach a robot.
YAs command and teach the robot two tasks of different complexity each, and are then asked to provide as many additional demonstrations as they are willing to.
Our study controls two sets of independent variables: the method of task completion in Phase 1 (manual execution vs. verbally instructing a VLA) and the teaching interface in Phase 2 (leader-follower vs. VR). 
Together, these design choices allow us to examine how well the capabilities demonstrated with expert data extend to general users, and users' perceptions of commanding and teaching a VLA-enabled robot.

\subsection{Research Questions}
We investigate the following research questions:

\noindent\textbf{RQ1:} How effectively can general users command VLA models to perform everyday tabletop manipulation tasks?

\noindent\textbf{RQ2:} Do general users prefer instructing a robot to perform standard tabletop manipulation tasks or doing the tasks themselves?

\noindent\textbf{RQ3:} How effectively can general users teach new tasks to VLA models through different interfaces?

\noindent\textbf{RQ4:} What are users' subjective perceptions of different robot teaching interfaces, and how much time and effort are they willing to spend teaching a VLA?






\subsection{Procedure}
We conduct two IRB-approved within-subjects studies: first with a general population that tends younger (YA study) and second with older adults over the age of $50$ from our community (OA study). 
The studies are similar, but the OA population performs a smaller subset of the tasks performed by the YA population. 
This is because we did not want our older adult subjects to be fatigued. The YA and OA studies took $2.5$ and $1.25$ hours to complete across two days. 
Each study consists of two evaluation phases, with each phase following a $1 \times 2$ within-subjects design. 

On the first day, participants provide informed consent, complete a pre-survey, and receive an instruction manual and introductory video explaining the study procedure.

\noindent\textbf{Phase 1: Robot Instruction vs. Manual Task Performance (P1).}
In Phase 1, participants complete tasks using two mechanisms: instructing the robot with language to perform the task and manually performing the task themselves. The OAs complete one task, and the YAs complete two.
Participants complete all tasks with one mechanism and a post-survey evaluating it, then repeat this with the other mechanism.
For each task, participants first watch a demonstration video of the target task and then complete the task with the designated mechanism.
The order of the two methods and the tasks for each method vary across participants.

\noindent\textbf{Phase 2: Robot Teaching with Two Interfaces (P2).}
Before Phase 2, participants receive an instruction manual and an introductory video on the teaching procedure.
Participants teach the robot new tasks using two teleoperation interfaces, with YAs teaching two tasks per interface and OAs teaching one task per interface.
For each interface, a researcher explains the basic controls, and participants must complete a practice task successfully at least three times before the teaching session.
For each teaching task, participants watch a demonstration video, record a language instruction for the task, and provide five demonstrations with the designated interface.
Participants may voluntarily discard and repeat any demonstration, while researchers only discard demonstrations where the task is not completed or the robot enters a collision state.
After completing all tasks with one interface, participants complete a post-survey on that interface and repeat the procedure with the other interface, followed by a comparative survey of both interfaces.

\noindent\textbf{Phase 3: Self-Directed Robot Teaching (P3).}
Phase 3 is conducted with YAs only. 
Participants are asked to imagine teaching the robot a new task, placing a bowl on a plate, for future use. 
They choose their preferred interface and provide as many demonstrations as they wish within $30$ minutes, with the option to stop at any time. 
This phase measures the users' practical preference and the time and effort users are willing to invest in teaching a robot.

\noindent\textbf{Post-Study Interview (PI).}
At the end of the first session, we conduct a short verbal interview with both YAs and OAs to gather open-ended feedback on their experiences with the robot.

\noindent\textbf{Post-Training Evaluation (PT).} 
We roll out each policy trained on user-provided data $10$ times, randomly sample one rollout video per task, and combine the sampled videos into one evaluation video per teaching interface (two tasks for YAs, one for OAs).
Participants receive the evaluation survey by email: they watch the video for one interface and complete a post-survey on the performance, repeat this for the other interface, and then complete a comparative survey.

\subsection{Metrics}

We collect subjective measures through a Pre-Study Survey, Phase 1 Post-Surveys, Phase 2 Post-Surveys, a Phase 2 Comparative Survey, a Phase 3 Post-Survey (only for YAs), and Follow-up Evaluation Surveys.
We also collect objective metrics, including task and policy success rates, interaction and teaching time, and the number of demonstrations provided by users.
At the end of the in-person session, we conduct a short verbal interview to collect open-ended feedback on participants' experiences. 
All questionnaires and interview questions are available on our \webpage.
We first describe the variables measured and the corresponding surveys or instruments.

\noindent\textbf{Demographics and Prior Experience.}
We collect participants' demographics, prior robotics and computer experience, and self-reported technology expertise with interfaces such as smartphones, VR headsets, and household robots in the Pre-Study Survey.

\noindent\textbf{Personality.}
We employ the $20$-item Mini-IPIP~\cite{miniipip} to measure the Big-Five personality traits.

\noindent\textbf{Attitudes Toward Robots.}
Negative Attitudes toward Robots Scale (NARS)~\cite{nars} is used to measure participants' baseline attitudes toward robots.

\noindent\textbf{Workload.}
NASA-TLX~\cite{tlx} measures users' perceived workload.


\noindent\textbf{Trust.}
The 14-item Trust Perception Scale-HRI~\cite{trust-hri} is used to measure participants' trust.

\noindent\textbf{Usability.}
Interface usability is measured using the System Usability Scale (SUS)~\cite{sus}.

\noindent\textbf{Social Perception (Warmth, Competence, and Discomfort).}
Robotic Social Attributes Scale (RoSAS)~\cite{rosas} is used to measure the Warmth, Competence, and Discomfort of the interactions.

\noindent\textbf{Perceived Intelligence.}
The Godspeed Perceived Intelligence scale~\cite{godspeed} is used to measure participants' perceptions of the learned robot behavior.

\noindent\textbf{Subjective Performance.}
We employ a customized four-item survey to measure subjective evaluation of the learned robot behavior.

\noindent\textbf{Teaching Preference.}
We employ a customized survey that asks participants to choose between the two interfaces across a list of descriptive attributes. 

\noindent\textbf{Post-Training Preference.}
We employ a customized questionnaire that asks participants to choose between the two teaching methods across a list of questions comparing the resulting learned robot behaviors of the two teaching interfaces. 

\noindent\textbf{Pre-Study Metrics.}
Before interacting with the robot, we collect \textbf{Demographics and Prior Experience}, \textbf{Personality}, and \textbf{Attitudes Toward Robots}.
These variables serve as covariates in our statistical models.

\noindent\textbf{P1 Metrics.}
For assessing user effectiveness in  commanding  the VLA (RQ1), we record \textbf{robot task success} under verbal instruction and \textbf{task completion time} for each method.
For RQ2, we collect \textbf{Workload} and \textbf{Trust}, as failures under language commanding may increase users' workload and reduce users' reliance on the robot.

\noindent\textbf{P2 Metrics.}
We record the \textbf{total interaction time} to assess teaching effort  (RQ3)  for each interface. We also measure the \textbf{number of failed demonstrations} per task per interface.
Four measures are included to capture users' experience with each teaching interface (RQ4): \textbf{Workload} for the effort of teaching, \textbf{Usability} to measure subjective benefits of the interfaces, \textbf{Social Perception} to measure the users' view of the robot they teach, and \textbf{Teaching Preference} as a direct binary comparison between the two interfaces.

\noindent\textbf{Phase 3 Metrics.}
We measure the time and effort users are willing to invest in teaching (RQ4). For this measure we record, for YAs, the \textbf{selected interface}, the \textbf{voluntary teaching time}, the number of \textbf{collected demonstrations}, and \textbf{Workload}.

\noindent\textbf{Post-Training Evaluation Metrics.}
To assess how well the VLA learns from users' demonstrations (RQ3), we measure \textbf{robot task success rate} for each participant, task, and teaching interface.
We study users' judgements of the behaviors learned from their own demonstrations (RQ4). For this, we solicit \textbf{Perceived Intelligence}, \textbf{Trust}, and \textbf{Subjective Performance} for each interface. Additionally, we collect \textbf{Post-Training Preference}, a head-to-head comparison of the policies learned from the two interfaces.


\subsection{Task Domains}
We design a tabletop manipulation domain using a Franka FR3 robot arm, a three-level drawer, a panda toy, a soft block, a plastic bowl, a lion toy, and a basket. The domain consists of four tasks (Fig.~\ref{fig:banner}). 
\textit{Phase 1} (commanding): (P1T1) closing the drawer, requiring articulated object manipulation; and (P1T2) placing the panda toy in the drawer and closing it, combining pick-and-place with articulated object manipulation. 
\textit{Phase 2} (teaching): (P2T1) placing the lion toy in the basket, a simple pick-and-place task; and (P2T2) placing the soft block in the bowl, a pick-and-place task with $3$ cm error tolerance.
P2T2 was deliberately chosen to be more challenging and to demand greater focus during teleoperation. OAs perform only P1T1 and P2T1 while YAs perform all four tasks. 
We choose these tasks because they closely resemble the tabletop manipulation on which SoTA VLAs perform strongly with expert-provided demonstrations~\cite{embodimentcollaboration2025openxembodimentroboticlearning,droid}, allowing us to examine how these capabilities translate to non-expert users; realistic household domains would have introduced confounds whose effects are harder to distinguish.

\subsection{Teleoperation Interfaces}
As shown in Fig.~\ref{fig:banner}, we compare two representative teleoperation interfaces for collecting robot demonstrations: a GELLO leader-follower system~\cite{gello} and a Meta Quest VR headset~\cite{quest}.
\textbf{GELLO} is a leader--follower teleoperation interface with a kinematic structure that mirrors the robot arm. 
Each joint of the GELLO leader corresponds to a joint of the Franka FR3, and the measured joint angles are directly mapped to the robot's joint commands.
As a result, moving the leader arm directly specifies the configuration of the robot arm for teleoperation. 
The \textbf{VR Headset} teleoperation interface uses a Meta Quest headset and handheld controller to control the Franka FR3 in Cartesian space.
The relative pose of the handheld controller is mapped to a target end-effector pose for the robot, which is converted into robot motion through inverse kinematics.

\begin{figure}
    \includegraphics[width=0.45\textwidth]{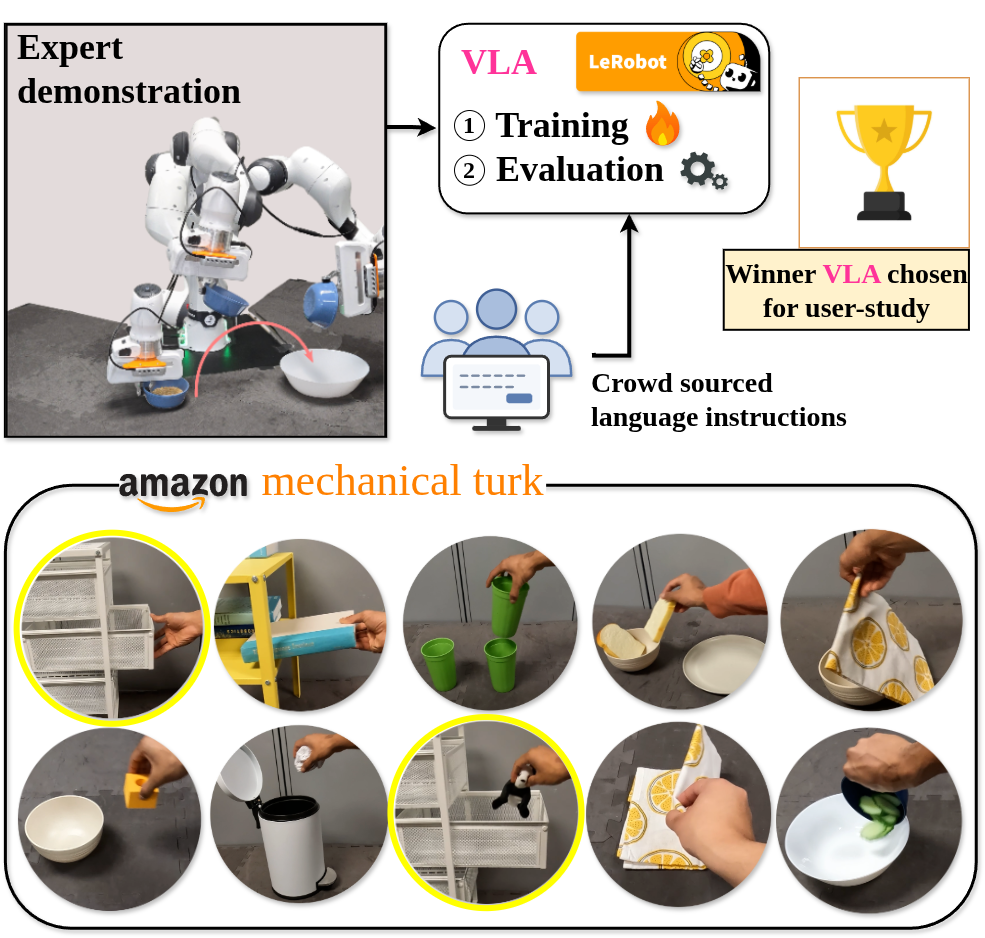}
  \caption{User-study VLA selection. We collect expert demonstrations for $10$ tabletop manipulation tasks and pair them with crowdsourced language instructions to fine-tune candidate VLAs. The VLA models are then evaluated on the robot with held-out instructions to pick the best-performing VLA ($\pi_{0.5}$) for the user study. Phase 1 tasks are part of the fine-tuning dataset and are highlighted with a yellow border.}
  \label{fig:val_training}
\end{figure}

\subsection{VLA Training and Evaluation}
To select the VLA for our user study, we first evaluated four SoTA open-source candidates: SmolVLA~\cite{shukor2025smolvla}, X-VLA~\cite{zheng2026x}, $\pi_{0.5}$~\cite{pi05}, and GR00T N1~\cite{bjorck2025gr00t}. 
To fine-tune them for Phase 1, we curated a multi-task dataset of $10$ tasks with $50$ robot demonstrations each, collected using the VR interface. 
We paired the demonstrations with open-ended language instructions crowdsourced on Amazon Mechanical Turk (AMT)~\cite{crowston2012amazon}, which was deemed IRB-exempt.
Workers watched a video of a human performing each task, wrote an instruction commanding a robot to perform it, and were paid $\$3$ for valid instructions on all $10$ tasks.

Since the VLA was not an independent variable in our study, we selected the best-performing VLA through the process in Fig.~\ref{fig:val_training}.
Each model is fully fine-tuned from its public checkpoint~\cite{cadene2026lerobot} and evaluated on $20$ held-out language instructions per task; $\pi_{0.5}$ performed best and was used for all subsequent experiments.

During Phase 2, users provided $5$ demonstrations per task for each teaching interface. We excluded demonstrations that involved collisions or left the task in an unrecoverable state. Users repeated those demonstrations until they had $5$ successful trajectories per task and interface. 
We fully fine-tuned two $\pi_{0.5}$ models per user, on VR and GELLO demonstrations, respectively.
We evaluated performance by rolling out each fine-tuned VLA $10$ times using the language instruction provided by the user during the study.
We discuss the task taxonomy and model details on our \webpage.

\section{Experimental Results}
\begin{figure*}
    \includegraphics[width=0.95\textwidth]{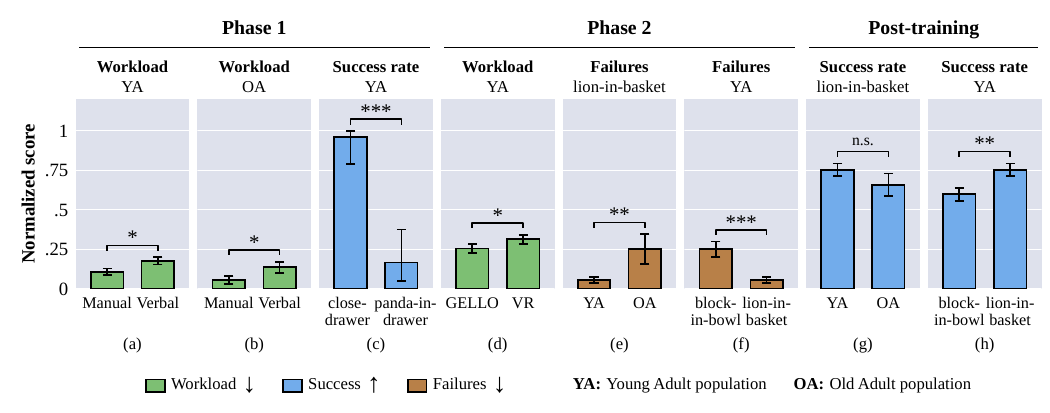}
  \caption{Summary of key results from the three study phases. Bars and error bars show normalized mean $\pm$ SEM.
Stars denote significance levels: $p<.05$ ($\ast$), $p<.01$ ($\ast\ast$), and $p<.001$ ($\ast\ast\ast$); n.s.\ denotes a non-significant difference. All ANOVAs and significance tests are computed on the unnormalized measures. (a) P1 YA Workload, Manual vs. Verbal: YA users experience significantly higher workload with verbal instruction; (b) P1 OA Workload, Manual vs. Verbal: OA users experience significantly higher workload with verbal instruction; (c) P1 YA Success Rate, close-drawer vs.\ panda-in-drawer: the VLA achieves a significantly higher success rate on the easier task of close-drawer; (d) P2 YA Workload, GELLO vs.\ VR: YA users experience significantly higher workload with VR; (e) P2 Demonstration Failures, YA vs. OA: OA experience significantly more demonstration failures than YA; (f) P2 YA Demonstration Failures, block-in-bowl vs. lion-in-basket: YA users experience significantly more demonstration failures on the harder block-in-bowl task; (g) PT Success Rate, YA vs. OA: no significant difference in success rate is observed between YA and OA; (h) PT YA Success Rate, block-in-bowl vs. lion-in-basket: the VLA achieves a significantly higher success rate on lion-in-basket. 
}
  \label{fig:results}
\end{figure*}

We report results from $24$ younger adult participants ($15$ male; $9$ female; mean age$=25.2$; SD $=4.68$) and $12$ older adult participants with ages over $50$ ($6$ male; $6$ female; mean age$=65.7$, SD$=12.32$). 
The YA sample size was chosen using Cohen's $d$ as a guide to capture medium-to-large effects on task success rate within the constraints of a two-hour study~\cite{cohen1988statistical}, while the OA sample size was determined by our access to the older-adult population.
Participants were recruited by advertisements in local communities, retirement communities, and social media.
Participants report limited prior robotics experience, with YAs and OAs reporting an average of $0.79$ (SD $=1.28$) and $0.08$ (SD$=0.29$) years, respectively.
The YA and OA participants were compensated with a \$35 and \$50 Amazon gift card respectively for their time.
We treat the two populations as separate experiments and report their results separately, with the order of conditions counterbalanced within each phase. A significance level of $\alpha = 0.05$ is used for all statistical tests. 

For comparisons between two within-subject conditions, we first test the normality of the paired difference scores using the Shapiro--Wilk test.
If the normality assumption is satisfied, we employ a paired-samples $t$-test; otherwise, we use the Wilcoxon signed-rank test as its non-parametric alternative.
No multiple testing correction is needed because each factor has only two levels in our experiments.
For analyses involving additional factors or covariates, we verify normality of residuals using the Shapiro--Wilk test and homogeneity of variance using Levene's test.
When these assumptions are satisfied, we conduct ANOVA using a linear mixed-effects model with participant as a random effect. 
Complete model specifications, statistical results, and assumption checks are provided on our \webpage.

\noindent\textbf{RQ1: Effectiveness in commanding VLA-controlled robots.}
For YAs, the VLA completes the drawer-closing task with a success rate of $95.8\%$, and the panda-in-drawer task with a success rate of $16.7\%$.
The exact McNemar test suggests that the VLA's success differs significantly between the two tasks ($p<.001$).
We observe the VLA model to be brittle in repeated uses across the study for the panda-in-drawer task as there are pose variations of the articulated objects and the grasped object during the study even with marked locations. We describe this brittleness issue in the discussion section with more details. 
For OAs, the VLA achieves a success rate of $83.3\%$ on the drawer-closing task.

The Wilcoxon signed-rank test suggests that YAs spend significantly more time instructing the robot ($M=3.75$, $SD=1.03$ min) than manually performing the tasks ($M=1.98$, $SD=1.08$ min; $p<.001$, $r=.88$). 
The OAs similarly spend significantly more time instructing the robot ($M=2.25$, $SD=0.57$ min) than manually performing the task ($M=0.80$, $SD=0.29$ min), as indicated by a paired t-test ($t=7.74$, $p<.001$, $d=2.23$).


\noindent\textbf{RQ2: User preferences for robot control.}

\noindent\textbf{Workload.}
Both populations report higher workload when verbally instructing the robot than when manually performing the tasks.
For YAs, ANOVA shows a significant difference in workload between verbal instruction and manual task performance ($F(1,25.0)=5.93$, $p<.05$), with higher NASA-TLX scores for verbal instruction ($M=4.35$, $SD=2.17$) than for manual task performance ($M=3.05$, $SD=1.89$).
Similarly, ANOVA indicates that OAs experience significantly higher workload during verbal instruction ($M=3.58$, $SD=2.29$) than during manual task performance ($M=2.07$, $SD=1.55$; $F(1,11.0)=8.92$, $p<.05$).

\noindent\textbf{Trust.}
Both populations report lower trust when verbally instructing the robot than when manually performing the tasks. 
For YAs, ANOVA shows that the method used to complete the task has a significant effect on trust ($F(1,23.0)=17.55$, $p<.001$). 
YAs report lower trust during verbal instruction ($M=48.27$, $SD=17.34$) than during manual task performance ($M=65.60$, $SD=22.98$).
For OAs, the ANOVA test also reveals a significant effect of task completion method on trust ($F(1,14.0)=8.18$, $p<.05$). 
Trust averages $70.18$ ($SD=31.76$) under verbal instruction, compared with $95.00$ ($SD=7.09$) when performing the task manually.


\noindent\textbf{RQ3: User effectiveness in teaching novel tasks to VLA models with different interfaces.} 
To answer RQ3, we evaluate users' effectiveness in teaching novel tasks through the two interfaces by examining the number of failed demonstrations, teaching time, and the downstream success of the resulting VLA policies.

\noindent\textbf{Number of Failed Demonstrations.}
For YAs, a negative binomial mixed-effects model reveals a significant difference in failed demonstration counts between tasks ($z=-3.94$, $p<.001$).
YAs experience an average of $2.25$ ($SD=2.13$) failed demonstrations for the block-in-bowl task, compared with $0.50$ ($SD=0.88$) for the lion-in-basket task.
In comparison, OAs experience more failed demonstrations on the shared lion-in-basket task, with an average of $2.25$ ($SD=2.96$) failures.
A negative binomial model shows that the difference between age groups is significant ($z=2.77$, $p<.01$).

\noindent\textbf{Teaching Time.}
ANOVA finds no significant effect of teaching interface on teaching time for YAs ($F(1,23.0)=2.50$, $p=.128$). 
YAs spend an average of $17.57$ and $18.65$ minutes teaching with GELLO and VR, respectively. 
However, ANOVA on the Gamma generalized linear mixed-effects model shows that the teaching interface has a significant effect on teaching time for OAs ($\chi^2(1)=8.58$, $p<.005$).
OAs spend more time teaching with VR ($M=16.05$, $SD=2.79$ min) than with GELLO ($M=13.58$, $SD=6.23$ min).

\noindent\textbf{Post-Training Success Rate.}
For YAs, policies trained from GELLO demonstrations achieve an average rollout success rate of $74.79\%$ ($SD=21.94$), compared with $60.21\%$ ($SD=25.60$) for those trained from VR demonstrations. 
ANOVA does not find a significant effect of teaching interface on rollout success ($F(1,25.0)=4.22$, $p=.051$), and the estimated effect (GELLO $-$ VR) is $+14.58$ percentage points~(pp) ($95\%$ CI $[-0.03, +29.20]$).
For OAs, policies achieve an average success rate of $62.50\%$ ($SD=35.19$) with GELLO demonstrations and $69.17\%$ ($SD=28.11$) with VR demonstrations. 
ANOVA does not find a significant effect of teaching interface on rollout success ($F(1,11.0)=0.33$, $p=.580$).

However, ANOVA indicates a significant effect of task on post-training success rate for YAs ($F(1,25.0)=9.75$, $p<.005$).
Averaged across the two teaching interfaces, the lion-in-basket task achieves a success rate of $75.21\%$ ($SD=19.92$), compared with $59.79\%$ ($SD=20.03$) for the block-in-bowl task, and the estimated effect (lion-in-basket $-$ block-in-bowl) is $+15.42$ percentage points ($95\%$ CI $[+5.25, +25.58]$).
For the shared lion-in-basket task, ANOVA does not find a significant effect of age group on rollout success rate ($F(1,34.0)=1.52$, $p=.227$), and the estimated effect (YA $-$ OA) is $+9.38$ percentage points ($95\%$ CI $[-7.77, +26.52]$).

\noindent\textbf{RQ4: Subjective perceptions of different robot teaching interfaces.}
To answer RQ4, we examine users' subjective perceptions of the two teaching interfaces and the time and effort they are willing to invest in teaching a VLA.
We evaluate workload, usability, and interface preference during teaching, as well as users' evaluations and preferences after observing the learned robot behaviors.
Finally, we report the time and number of demonstrations users voluntarily provide when given the opportunity to continue teaching in P3.

\noindent\textbf{P2 Workload.}
ANOVA shows a significant effect of teaching interface on NASA-TLX workload for YAs ($F(1,23.0)=6.07$, $p<.05$), with no significant effect on other covariates. 
YAs experience a higher workload when teaching with VR ($M=6.94$, $SD=2.69$) than with GELLO ($M=5.82$, $SD=2.61$). 
In contrast, we find no significant effect of teaching interface on workload for OAs ($F(1,11.0)=0.83$, $p=.382$).

\noindent\textbf{Usability.}
ANOVA shows no significant effect of teaching interface on usability 
for YAs. 
YAs report SUS scores of $M=74.90$ ($SD=11.48$) for GELLO and $M=73.23$ ($SD=10.92$) for VR. 
However, ANOVA indicates a significant difference in SUS scores between GELLO and the VR headset for OAs ($F(1,11.0)=7.77$, $p<.05$), with higher usability ratings for GELLO ($M=82.50$, $SD=16.17$) than for VR ($M=72.50$, $SD=19.01$).

\noindent\textbf{Interface Preference.}
The Wilcoxon signed-rank test indicates no significant preference between GELLO and VR for YAs ($W=140.50$, $p=.783$, $r=.06$), with a mean preference difference of $0.46$ ($SD=8.30$).
For OAs, the one-sample $t$-test indicates a significant preference for GELLO ($t=-2.36$, $p<.05$, $d=-.68$), with a mean preference difference of $-3.83$ ($SD=5.62$).

\noindent\textbf{Post-Training Performance Evaluation.}
For YAs, ANOVA shows a significant effect of teaching interface on subjective performance evaluation ($F(1,29.0)=5.93$, $p<.05$). 
The performance learned from GELLO demonstrations is rated higher ($M=3.77$, $SD=1.06$) than from VR demonstrations ($M=3.07$, $SD=1.11$) by the YAs.
In contrast, ANOVA shows no significant effect of teaching interface for OAs ($F(1,11.0)=2.34$, $p=.154$), with performance ratings of $M=4.27$ ($SD=0.71$) for GELLO and $M=3.85$ ($SD=1.09$) for VR.

\noindent\textbf{Post-Training Preference.}
In the subjective head-to-head comparison of the policies learned from the two interfaces, the Wilcoxon signed-rank test indicates no significant overall preference for YAs ($W=91.50$, $p=.082$, $r=-.39$), with a mean preference difference of $-0.92$ ($SD=2.39$). 
However, the same test indicates a significant overall preference for GELLO among OAs ($W=10.00$, $p<.05$, $r=-.74$), with a mean preference difference of $-1.83$ ($SD=1.99$).

\noindent\textbf{Effort and Time Willing to Teach.}
When given the opportunity to voluntarily continue teaching the VLA, YAs spend an average of $7.44$ mins ($SD=6.47$, $Mdn=5.70$) teaching and provide an average of $10.00$ demonstrations ($SD=10.04$, $Mdn=6.00$).

\section{Discussions}
\textbf{RQ1: Effectiveness of Commanding a VLA.}
Our results show that general users can successfully command a robot through a VLA, but its reliability varies substantially across tasks.
Despite the diverse language instructions provided by users, the VLA achieves high success on the simpler drawer-closing task for both populations.
However, its performance drops substantially on the longer panda-in-drawer task (P1T2), where it fails in a majority of the trials.
During VLA training, the drawer was placed at a fixed location; however, during the user study, the drawer placement is not consistent as the drawer is on the table only for two tasks with changes in poses necessitated by the experimental protocol. This failure occurs despite our efforts to reproduce this setup with marked locations. Minor changes in the pose and orientation of the drawer cause failed trials at a higher rate due to out-of-distribution errors.
In many failed trials, the VLA is unable to get the panda toy completely in the open drawer, causing it to fall onto the table, leading to failures. This result demonstrates the brittleness of the best VLA models even when fine-tuning with $50$ demonstrations, which is in line with most VLA literature recommendations.  

Additionally, we find that both populations spend substantially more time instructing the robot through the VLA than manually performing the same tasks.
The tabletop manipulation tasks commonly used with current VLAs are relatively simple for humans: participants complete these tasks much faster themselves while also achieving more reliable task completion.
Without considering repeated task execution or settings in which direct manipulation is difficult for the user, the effectiveness gain from delegating these tasks through a VLA is not yet evident for these tabletop tasks. 

\noindent\textbf{RQ2: Perceptions of Instructing a VLA.}
Our subjective measures consistently favor manual task performance over instructing the robot through the VLA in the tabletop manipulation domain.
Both populations experience significantly higher workload when instructing the robot through the VLA than when completing the tasks manually.
This is consistent with our objective observations: the tasks are relatively simple for users to perform and require substantially less time when completed manually, whereas instructing a VLA requires users to formulate language commands, a novel interaction that requires additional effort.

Users from both age groups also report significantly lower trust when instructing the robot through the VLA than when performing the tasks themselves.
While users have full control over the task execution when performing the task manually, VLA-mediated instruction requires them to rely on the model to correctly understand their intentions from language instructions and control the robot to perform the intended task.




\noindent\textbf{RQ3: Effectiveness of Teaching a VLA.}
Consistent with prior LfD studies, our results show that the task being taught reliably affects the effectiveness of teaching VLAs~\citep{demonstration-quality-study, smith2024towards}, while the effect of the teaching interface remains inconclusive.
For the teaching interface, we do not find a significant effect on downstream policy success for either age group.
However, the estimated effect is large in magnitude with high uncertainty for YAs, so we do not draw a conclusion on the effect of the interface.

In contrast, we find that task difficulty has a significant effect on policy performance for YAs, with substantially lower success on the harder P2T2 task, which requires higher precision for object grasping.
Users also experience significantly more failed demonstrations than when teaching the easier P2T1 task, indicating that the harder task presents greater challenges for users during demonstration.
Task difficulty affects both sides of teaching: on a harder task, users struggle more to demonstrate~\cite{smith2024towards}, and the VLA achieves poorer downstream performance~\cite{demonstration-quality-study}.

OAs experience more failed demonstrations than YAs when teaching the same task, while we do not find a significant difference in their downstream policy success.
Since policies are trained only on successful demonstrations, with failed ones discarded, OAs can provide demonstrations from which the VLA learns, but at a higher cost in teaching effort.
Although this pattern aligns with \citet{hedlund2024developing}, we also observe high uncertainty in the effect of age group.
We therefore do not conclude that age group has no effect on downstream learning outcomes.

\noindent\textbf{RQ4: Subjective Perceptions for Teaching a VLA.}
Although we find significant differences in several subjective measures, our subjective evaluations do not show a consistent preference for either teaching interface across both age groups, in line with findings from \citet{aoki2026user}.
YAs report lower workload with GELLO and rate the resulting learned performance higher, while OAs rate GELLO as more usable and prefer it, so no single measure favors one interface in both groups.
Despite preferring to perform tasks themselves over commanding the robot, users are willing to invest non-trivial time and effort in teaching the VLA: given the opportunity to continue teaching, YAs voluntarily spend over seven minutes and provide ten demonstrations on average.

\section{Limitations}
Our participant sample is primarily drawn from a university campus for YAs and retirement communities for OAs, which may not fully represent the broader population especially with respect to education and economic status.
In addition, we focus on relatively simple tabletop manipulation tasks, which capture only a limited subset of the activities for which users may want robotic assistance; future work should examine more representative household and manufacturing tasks.
Our study also considers a limited number of VLAs, with the user study conducted on $\pi_{0.5}$ only, so the findings may not generalize to other models.
Finally, participants interact with the robot over a relatively short period and observe only one round of learning results. Longer-term and repeated interactions may change how users perceive the value of commanding and  teaching new tasks to a VLA-controlled robot.

\section{Conclusions}
In this work, we study how the general public interacts with a state-of-the-art VLA model through natural-language instructions and teaches new robot tasks using two widely adopted interfaces: a leader--follower setup and a VR-based controller.
We conduct two human-subjects studies with distinct age groups, younger and older adults, and identify some key findings.

First, for the tabletop manipulation tasks commonly targeted by current VLAs, users still favor performing the tasks themselves over verbally instructing the robot.
Manual execution is faster and achieves higher task completion rates, while users also experience lower workload and report higher trust when performing the tasks themselves. 
Second, when teaching new tasks to the VLA, task difficulty affects both the teaching process and the learning outcome: users experience more failures when teaching harder tasks, and the VLA achieves lower performance on those tasks.
We do not find significance of the teleoperation interface on downstream policy performance, although the estimated effect for younger adults is large with high uncertainty, and neither interface is consistently rated better by both age groups in subjective evaluations.
Moreover, older adults experience more demonstration failures than younger adults, while we do not find a significant difference in downstream policy performance between the two groups; older adults can thus teach the VLA, but at a higher cost in teaching effort.

Finally, despite preferring to perform the tasks themselves rather than command the robot, users still show a willingness to invest time and effort in teaching the VLA, voluntarily spending additional time and providing multiple demonstrations when given the opportunity.
Our findings on task difficulty, age, and teaching interfaces align with prior LfD studies, while offering new insights into how novice users command and teach VLAs. 
Our work also informs interface design and provides realistic effort guidance for user training of robots, and highlights the need for continued VLA development to ensure consistent success rates.

\begin{acks}
    This material is based upon work supported by the Air Force Office of Scientific Research under award number FA9550-24-1-0239. Any opinions, findings, and conclusions or recommendations expressed in this material are those of the author(s) and do not necessarily reflect the views of the United States Air Force. We also want to thank our anonymous reviewers for providing great feedback and making the work stronger.
\end{acks}

\bibliographystyle{ACM-Reference-Format}
\bibliography{sample-base}


\end{document}